\documentclass[conference]{IEEEtran}

\usepackage{cite}
\usepackage{amsmath,amssymb,amsfonts}
\usepackage{algorithmic}
\usepackage{algorithm}
\usepackage{multirow}
\usepackage{graphicx}
\usepackage{svg}
\usepackage{textcomp}
\usepackage{xcolor}
\usepackage{booktabs}
\usepackage[table]{xcolor}

\newcommand{\sd}[1]{{\scriptsize$\,\pm\,$#1}}      
\newcommand{\stdm}{\cellcolor{gray!15}}            

\def\BibTeX{{\rm B\kern-.05em{\sc i\kern-.025em b}\kern-.08em
    T\kern-.1667em\lower.7ex\hbox{E}\kern-.125emX}}
\begin{document}

\title{\huge VSGL: Efficient Graph Regression and Classification via Dual-Branch Hyperdimensional Encoding} 


\author{
\IEEEauthorblockN{
Hamed Poursiami\IEEEauthorrefmark{1}, 
Shay Snyder\IEEEauthorrefmark{1}, 
Guojing Cong\IEEEauthorrefmark{2}, 
Thomas Potok\IEEEauthorrefmark{2}, 
Maryam Parsa\IEEEauthorrefmark{1}}\\[0.3em]
\IEEEauthorblockA{\IEEEauthorrefmark{1}Department of Electrical and Computer Engineering, George Mason University, Fairfax, VA, USA}
\IEEEauthorblockA{\IEEEauthorrefmark{2}Oak Ridge National Laboratory, Oak Ridge, TN, USA}\\[0.3em]
{\small\tt{hpoursia@gmu.edu, ssnyde9@gmu.edu, congg@ornl.gov, potokte@ornl.gov, mparsa@gmu.edu}}
}

\maketitle
\begin{abstract}
Hyperdimensional Computing (HDC) offers a lightweight alternative to Graph Neural Networks (GNNs) for graph learning, yet its capabilities beyond graph classification remain underexplored. 
This work introduces the Vector Symbolic Graph Learner (VSGL), a unified HDC framework supporting graph classification as well as single- and multi-target graph regression. VSGL encodes each graph through two complementary branches, one describing attributed local substructures and the other describing the structural roles of nodes, and fuses them into a single graph hypervector without any trainable encoder parameters. A ridge readout fitted in closed form then maps this hypervector to discrete or continuous targets. Evaluation across twelve benchmarks demonstrates higher mean accuracy on all eight classification datasets and lower root mean squared error on all four regression datasets compared with GNN baselines, alongside training speed-ups ranging from $17.7\times$ to $98.2\times$. Our dimensionality analysis further shows that classification accuracy is retained with compact representations, with $500$ dimensions still surpassing GNN baselines while training at least $78\times$ faster, and achieving lower inference latency on seven of the eight datasets. For regression, larger hypervector dimensions can further reduce prediction errors while preserving substantial training speed-ups.
\end{abstract}


\section{Introduction}
\label{sec:intro}

Graphs provide a natural representation of data in which both 
the characteristics of individual entities and the relationships 
between them carry meaningful information. Learning from such representations is central to numerous 
applications, including molecular property 
prediction~\cite{wu2018moleculenet,gilmer2017neural}, 
drug discovery~\cite{stokes2020deep}, and protein 
function prediction~\cite{gligorijevic2021structure}.
Depending on the application, graph-level learning involves either 
assigning a graph to a discrete class or predicting one or 
more continuous properties. Graph Neural Networks (GNNs) have become the dominant approach to both tasks~\cite{gilmer2017neural,kipf2017gcn,xu2019gin}. They update node representations by repeatedly aggregating information from neighboring nodes and pool them into a graph-level embedding.

 Although effective, fitting multi-layer GNNs requires iterative gradient-based optimization over sparse and irregular graph structures, which incurs substantial training costs, particularly as the size of graphs and datasets increases~\cite{wu2025survey,abadal2022computing}. These requirements make GNNs expensive to retrain as new data arrive and difficult to deploy on resource-constrained and emerging neuromorphic platforms~\cite{schuman2022opportunities}.

Hyperdimensional Computing (HDC), also known as 
Vector Symbolic Architectures (VSA), offers a brain-inspired alternative in which structured information is 
represented through high-dimensional distributed vectors and 
manipulated using simple algebraic operations~\cite{kanerva2009hyperdimensional,snyder2026qfhrr,kleyko2022survey}.  The compositional nature of these representations and their 
suitability for parallel computation make HDC particularly 
attractive for efficient learning and emerging computing 
architectures~\cite{karunaratne2020inmemory, poursiami2025scalable, tahmasivand2026vesga, kleyko2022vector}.

These properties have motivated a growing body of work on HDC for graphs. RelHD~\cite{kang2022relhd}, HDGL~\cite{dalvi2025hdgl}, and HypergraphX~\cite{cong2026hypergraphx} address node-level tasks such as node classification and link prediction. For graph classification, GraphHD~\cite{nunes2022graphhd} encodes graphs using PageRank node identifiers and hyperdimensional representations of their connectivity. VS-Graph~\cite{poursiami2026vs} 
introduces spike diffusion for structural node identification 
and aggregates multi-hop neighborhoods through associative message passing, which narrows the accuracy gap to GNNs. Both approaches rely exclusively on graph topology and leave potentially informative node and edge attributes unexploited. 
HDC has also been explored for molecular classification through subgraph-based 
encoding~\cite{verges2024molecular} and hyperdimensional 
molecular representations~\cite{jones2024hdbind}. 

Graph regression has received comparatively less attention 
within HDC-based graph learning. Gobin 
et al.~\cite{gobin2024exploration} extend GrapHD~\cite{poduval2022graphd} with spatial semantic pointers for bandgap prediction on materials, and 
HDF~\cite{teufel2026hyper} constructs 
hyperdimensional molecular fingerprints through iterative 
message passing for molecular property prediction.
Despite these domain-specific advances, the development 
of a unified HDC framework that achieves strong predictive 
performance and computational efficiency across graph 
classification and regression remains largely unexplored.

In this work, we present the Vector Symbolic Graph Learner 
(VSGL), a unified hyperdimensional framework for graph 
classification and regression. VSGL employs a dual-branch 
encoding architecture that independently captures attributed 
local substructures and multi-scale topological information. 
The resulting representations are fused into a fixed-dimensional 
graph hypervector and mapped to the target space through 
a closed-form readout, eliminating 
the need for iterative gradient-based optimization. Furthermore, 
the dimensionality of the graph hypervectors provides a 
direct means of adjusting representational capacity and 
computational cost. The main contributions of this work 
are summarized as follows.

\begin{itemize}

    \item We introduce a dual-branch hyperdimensional graph 
    encoder that fuses attributed neighborhood structures 
    obtained through Weisfeiler--Lehman (WL) relabeling with structural role 
    information derived from an enhanced spike diffusion 
    mechanism. The encoding captures complementary graph information without requiring trainable encoder parameters.

    \item We formulate graph classification and single- and multi-target graph regression within one HDC framework with a closed-form readout. Across twelve benchmark datasets, 
    VSGL achieves higher mean classification accuracy on all 
    eight classification benchmarks and lower root mean squared error (RMSE) on all 
    four regression benchmarks compared with GCN and GIN, 
    while accelerating training by $17.7\times$ to $98.2\times$ relative to the faster GNN baseline.

    \item We analyze the effect of hypervector dimensionality on predictive performance and computational cost. At $500$ dimensions, VSGL achieves higher mean accuracy than both GNN baselines across all eight classification datasets, while training $78\times$ to $124\times$ faster with lower inference latency on seven of them. For regression, we show that increasing dimensionality can further reduce prediction errors while preserving substantial training speed-ups.

\end{itemize}

\section{Preliminaries}
\label{sec:preliminary}

We consider a graph-level learning dataset $\mathcal{D} = \{(G_i, y_i)\}_{i=1}^{N}$ consisting of $N$ graph instances. Each graph $G_i = (\mathcal{V}_i, \mathcal{E}_i, \ell_{\mathcal{V}_i}, \ell_{\mathcal{E}_i})$ comprises a set of vertices $\mathcal{V}_i$, a set of edges $\mathcal{E}_i \subseteq \mathcal{V}_i \times \mathcal{V}_i$, and optional discrete attribute mappings $\ell_{\mathcal{V}_i}$ and $\ell_{\mathcal{E}_i}$ that assign categorical labels (such as atomic species or chemical bond types) to nodes and edges, respectively. The target $y_i$ is either a class in $\{1,\dots,C\}$ (graph classification) or a real vector in $\mathbb{R}^{T}$ representing single- or multi-target continuous graph properties (graph regression). In both cases, the goal is a function $f:\mathcal{G}\rightarrow\mathcal{Y}$ that generalizes to graphs unseen during training. We write $\mathcal{N}(v) = \{u \in \mathcal{V} \mid (u, v) \in \mathcal{E}\}$ for the neighbors of node $v$, and denote a multiset by $\{\!\!\{\cdot\}\!\!\}$.

\subsection{Hyperdimensional Computing}

Hyperdimensional Computing (HDC), also referred to as Vector Symbolic Architectures (VSA), is a brain-inspired computational paradigm that represents and manipulates information through high-dimensional distributed vectors, or \textit{hypervectors}, of dimensionality $D$ (typically $D \in [10^3, 10^5]$)~\cite{kanerva2009hyperdimensional,kleyko2022survey}. In this work, we operate over the bipolar hyperdimensional space $\mathcal{H} = \{-1, +1\}^D$. A fundamental statistical property of high-dimensional spaces is \textit{concentration of measure}: two independently drawn random bipolar hypervectors $\mathbf{a}, \mathbf{b} \in \{-1, +1\}^D$ exhibit an expected cosine similarity of zero with variance $1/D$, rendering them quasi-orthogonal with high probability~\cite{thomas2021theoretical}. HDC combines these representations through a set of simple algebraic operations. \textbf{Bundling} superposes multiple hypervectors, commonly through element-wise addition. The resulting vector represents the collection, with repeated symbols contributing proportionally to the sum, and may be retained in this form or thresholded to obtain a bipolar vector. \textbf{Binding} associates representations through operations such as element-wise multiplication ($\mathbf{a}\odot\mathbf{b}$), while \textbf{permutation} rearranges vector coordinates to distinguish roles or positions. Similarity is commonly evaluated through inner products or cosine similarity. Together, these operations provide a means of composing structured representations from elementary symbols without requiring a learned transformation for each composition~\cite{plate1995holographic,kleyko2022survey}.

\subsection{Weisfeiler--Lehman Relabeling}

The one-dimensional Weisfeiler--Lehman (1-WL) test~\cite{weisfeiler1968reduction} is an iterative color-refinement algorithm that characterizes local graph structure by summarizing rooted subtree neighborhoods. Each node $v \in \mathcal{V}$ is initialized with a discrete label $c^{(0)}(v)$ derived from its node attribute $\ell_{\mathcal{V}}(v)$, or set to a uniform constant or node degree when attributes are absent. At each refinement round $r = 1, \dots, R$, every node updates its label by hashing its current color together with the multiset of its neighbors' colors:
\begin{equation}
    c^{(r)}(v) = \operatorname{hash}\!\left(c^{(r-1)}(v), \, \{\!\!\{ c^{(r-1)}(u) \mid u \in \mathcal{N}(v) \}\!\!\}\right).
    \label{eq:wl}
\end{equation}
After $r$ rounds, the label $c^{(r)}(v)$ identifies the rooted subtree of depth $r$ centered at $v$. Collecting color occurrences across rounds $r = 0, \dots, R$ yields a discrete multiset summary of local substructures, forming the foundation of WL subtree graph kernels~\cite{shervashidze2011weisfeiler}.

\subsection{Graph Neural Networks}
Message-passing neural networks~\cite{gilmer2017neural} learn graph representations by iteratively updating each node's feature vector $\mathbf{x}_v^{(l)}$ across $L$ layers from its local neighborhood $\mathcal{N}(v)$,
\begin{equation}
  \mathbf{x}_v^{(l)} = \phi^{(l)}\!\Big(\mathbf{x}_v^{(l-1)},\;
  \operatorname*{AGG}_{u \in \mathcal{N}(v)} \psi^{(l)}\big(\mathbf{x}_v^{(l-1)}, \mathbf{x}_u^{(l-1)}\big)\Big),
  \label{eq:mpnn}
\end{equation}
where $\psi^{(l)}$ is a message function computing the contribution from neighbor $u$ to node $v$, $\operatorname*{AGG}$ is a permutation-invariant aggregation operator over the neighborhood $\mathcal{N}(v)$, and $\phi^{(l)}$ is a learnable update function that combines the aggregated message with the node's previous state. After $L$ layers, a global readout function (such as sum or mean pooling) aggregates $\{\mathbf{x}_v^{(L)} : v \in \mathcal{V}\}$ into a graph-level embedding for downstream prediction, with all parameters fitted end-to-end by gradient descent on a task loss. We compare against two standard instantiations of this framework: 

\textbf{Graph Convolutional Networks (GCN)}~\cite{kipf2017gcn} perform localized spectral filtering by computing a symmetrically degree-normalized average over each node's neighborhood with self-loops,
\begin{equation}
  \mathbf{x}_v^{(l)} = \sigma\!\left(\mathbf{W}^{(l)} \sum_{u \in \mathcal{N}(v) \cup \{v\}} \frac{1}{\sqrt{\tilde{d}_v \tilde{d}_u}}\, \mathbf{x}_u^{(l-1)}\right),
  \label{eq:gcn}
\end{equation}
where $\tilde{d}_v = |\mathcal{N}(v)| + 1$ is the self-loop degree, $\mathbf{W}^{(l)}$ is a learnable weight matrix, and $\sigma(\cdot)$ is a point-wise non-linearity.

\textbf{Graph Isomorphism Networks (GIN)}~\cite{xu2019gin} are formulated to match the discriminative power of the 1-WL test in Eq.~\eqref{eq:wl}. Rather than normalizing by degree, GIN uses sum aggregation to preserve neighborhood multiplicities and applies a multilayer perceptron (MLP) to approximate an injective update,
\begin{equation}
  \mathbf{x}_v^{(l)} = \operatorname{MLP}^{(l)}\!\left(\big(1 + \epsilon^{(l)}\big)\mathbf{x}_v^{(l-1)} + \sum_{u \in \mathcal{N}(v)} \mathbf{x}_u^{(l-1)}\right),
  \label{eq:gin}
\end{equation}
where $\epsilon^{(l)}$ weights the central node's representation relative to its neighbors.

\section{Methodology}
\label{sec:methodology}

\begin{figure*}[t]
  \centering
  \includegraphics[width=\textwidth]{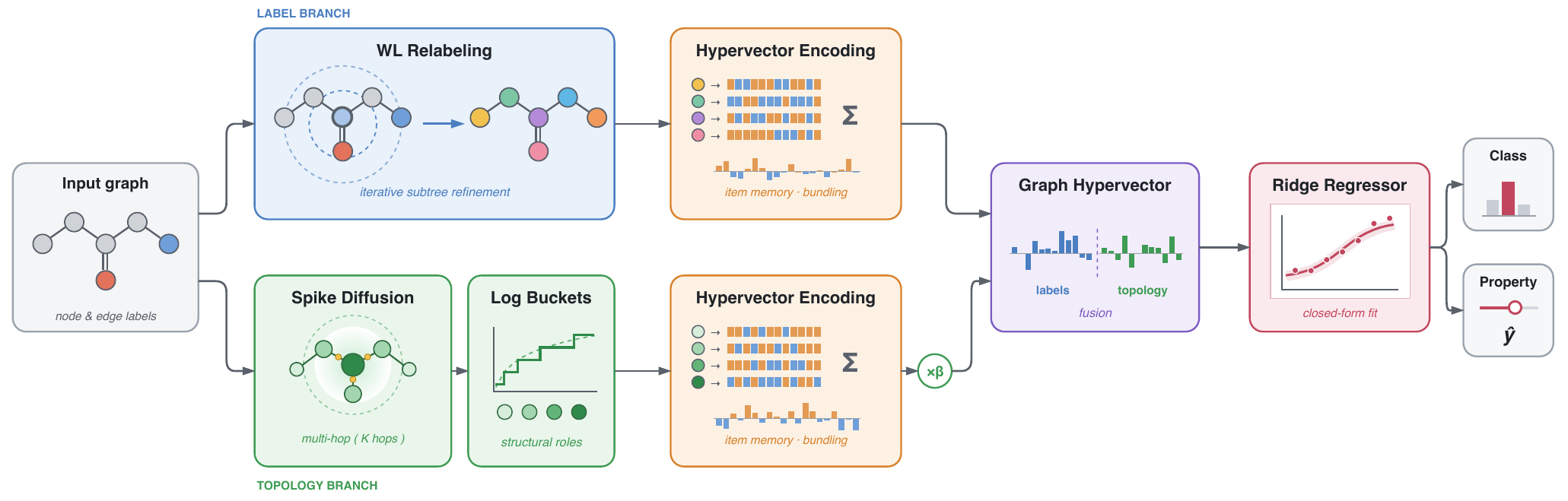}
  \caption{Overview of VSGL. A label branch encodes attributed rooted subtrees obtained by WL relabeling, and a topology branch encodes structural roles obtained by spike diffusion and logarithmic bucketing. The branch hypervectors are fused into a graph hypervector, and a closed-form ridge regressor predicts a class or a continuous property.}
  \label{fig:overview}
\end{figure*}

Fig.~\ref{fig:overview} illustrates the overall pipeline of VSGL as a unified framework for graph classification and regression. Given an input graph $G$, VSGL constructs a fixed-dimensional graph hypervector $\mathbf{h}(G) \in \mathbb{R}^{D}$ through two parallel encoding paths, a label branch and a topology branch, without any trainable encoder parameters. The two branch representations are fused into a single vector and passed to a closed-form ridge regressor that outputs either a class prediction or continuous graph properties.

\subsection{Label Branch}

The label branch captures attributed local substructures through iterative Weisfeiler--Lehman (WL) relabeling. Each node $v \in \mathcal{V}$ is initialized with $c^{(0)}(v) = \ell_{\mathcal{V}}(v)$, or with its degree when node attributes are absent, and node colors are refined over $R$ rounds following Eq.~\eqref{eq:wl}. When edge attributes $\ell_{\mathcal{E}}$ are available, each neighbor color is paired with the label of the connecting edge, so that the update becomes
\begin{equation}
\begin{aligned}
  c^{(r)}(v) &= \operatorname{hash}\!\big(c^{(r-1)}(v),\, \mathcal{M}^{(r-1)}(v)\big),\\
  \mathcal{M}^{(r-1)}(v) &= \{\!\!\{ \big(c^{(r-1)}(u),\, \ell_{\mathcal{E}}(u,v)\big) \mid u \in \mathcal{N}(v) \}\!\!\},
\end{aligned}
\label{eq:wl_edge}
\end{equation}
for $r = 1, \dots, R$. Retaining the colors generated across all rounds yields a multi-scale collection of discrete subtree identifiers, $\mathcal{S}_{\mathcal{L}}(G) = \{\!\!\{ c^{(r)}(v) \mid v \in \mathcal{V},\ 0 \le r \le R \}\!\!\}$, ranging from individual labels to attributed subtrees of depth $R$.

Each distinct identifier $s$ is assigned a random bipolar hypervector $\boldsymbol{\psi}_{\mathcal{L}}(s) \in \{-1,+1\}^{D/2}$ from an item memory, and the branch representation is formed by bundling the hypervectors of all identifiers in the graph,
\begin{equation}
  \mathbf{h}_{\mathcal{L}}(G) = \frac{1}{\sqrt{D/2}} \sum_{s \in \mathcal{S}_{\mathcal{L}}(G)} \boldsymbol{\psi}_{\mathcal{L}}(s).
  \label{eq:label_hv}
\end{equation}
Since independently drawn hypervectors are quasi-orthogonal, the inner product of two label hypervectors is dominated by the identifiers the corresponding graphs have in common, and similarity in this space reflects shared attributed substructures.

\subsection{Topology Branch}

The topology branch captures how each node is positioned within the connectivity of the graph, independently of its label. It builds on the spike diffusion mechanism of VS-Graph~\cite{poursiami2026vs}. Each node is initialized with a unit spike activation $s_v^{(0)} = 1$, which propagates across $K$ hops according to
\begin{equation}
    s_v^{(k)} = \sum_{u \in \mathcal{N}(v)} s_u^{(k-1)}, \qquad k = 1, \dots, K.
    \label{eq:diffusion}
\end{equation}  

The response $s_v^{(k)}$ equals the number of length-$k$ walks terminating at $v$ and therefore measures how densely the node is connected within its $k$-hop neighborhood. In VS-Graph, nodes are ranked by their final response (i.e., $s_v^{(K)}$) and the rank serves as the node identifier. A rank, however, is defined relative to the other nodes of the same graph, so equal ranks in graphs of different sizes or densities do not necessarily correspond to the same structural role. VSGL instead keeps the full diffusion profile $\big(s_v^{(1)}, \dots, s_v^{(K)}\big)$, which records how connectivity evolves from the immediate neighborhood to wider regions, and is directly comparable across graphs.

Raw diffusion scores can grow rapidly with hop depth and node degree and therefore span a wide range of values. Used directly as symbols, slight differences in connectivity would produce distinct identifiers, and structurally similar nodes would rarely share a representation. We therefore quantize each score on a logarithmic scale,
\begin{equation}
    b_v^{(k)} = \operatorname{round}\!\big(\rho \log_2(1 + s_v^{(k)})\big),
    \label{eq:log_bucket}
\end{equation}
where $\rho > 0$ controls the bin resolution. The quantized responses across all hops form a structural role tuple $\mathbf{b}_v = \big(b_v^{(1)}, \dots, b_v^{(K)}\big)$, which is encoded through a separate item memory $\boldsymbol{\psi}_{\mathcal{T}} \in \{-1,+1\}^{D/2}$ and bundled over all nodes,
\begin{equation}
    \mathbf{h}_{\mathcal{T}}(G) = \frac{1}{\sqrt{D/2}} \sum_{v \in \mathcal{V}} \boldsymbol{\psi}_{\mathcal{T}}(\mathbf{b}_v).
    \label{eq:topo_hv}
\end{equation}
The similarity of two topology hypervectors thus reflects the structural roles the corresponding graphs have in common.

\subsection{Fusion and Readout}

The representations obtained from the label and topology branches are combined through weighted concatenation to form the final graph hypervector
\begin{equation}
    \mathbf{h}(G) =
    \big[\mathbf{h}_{\mathcal{L}}(G) \,\Vert\,
    \beta\mathbf{h}_{\mathcal{T}}(G)\big]
    \in \mathbb{R}^{D},
    \label{eq:fusion}
\end{equation}
where $\beta \ge 0$ scales the contribution of the topology branch relative to the label branch.

To support both graph classification and regression within the same framework, VSGL maps the fused graph hypervector $\mathbf{h}(G)$ to its target using a ridge regressor. Classification targets are encoded as bipolar one-hot vectors $\mathbf{y}_i \in \{-1,+1\}^{C}$ (with $+1$ at the true class and $-1$ elsewhere), and regression targets are used directly as $\mathbf{y}_i \in \mathbb{R}^{T}$. Given $N$ training graphs with hypervectors $\mathbf{h}_i = \mathbf{h}(G_i)$ and targets $\mathbf{y}_i$, the regressor fits a mapping $g$ by minimizing the regularized least-squares objective
\begin{equation}
    \min_{g} \sum_{i=1}^{N} \|\mathbf{y}_i - g(\mathbf{h}_i)\|_{2}^{2} + \lambda \|g\|^{2},
    \label{eq:ridge}
\end{equation}
where $\lambda > 0$ controls the regularization strength. This objective admits a unique closed-form solution, obtained by solving a single linear system. At inference time, an unseen graph $G$ is encoded into $\mathbf{h}(G)$ and evaluated through $\hat{\mathbf{y}} = g(\mathbf{h}(G))$. For regression, $\hat{\mathbf{y}}$ directly provides the predicted graph properties, while for classification the predicted label is the class with the largest output, $\arg\max_{c} \hat{y}_c$.
\section{Experimental Setup}
\label{sec:experiments}

We evaluate VSGL on twelve graph-level learning benchmarks 
covering both classification and regression, and compare its 
predictive performance and computational efficiency against 
standard GNN architectures. All models are implemented in 
PyTorch~\cite{paszke2019pytorch} using PyTorch Geometric~\cite{fey2019fast} as the graph processing library. Experiments are conducted on an NVIDIA 
A100-SXM4 GPU with a 40 GB MIG partition. 

\subsection{Datasets}

For graph classification, we consider eight benchmark datasets 
from the TUDataset collection~\cite{morris2020tudataset}, including molecular graphs 
(MUTAG, PTC\_FM, BZR, COX2, and NCI1) and protein structures 
(ENZYMES, PROTEINS, and DD). For graph regression, we use 
Lipophilicity from MoleculeNet~\cite{wu2018moleculenet}, AQSOL and ZINC from 
the Benchmarking GNNs collection~\cite{dwivedi2023benchmarking}, and Peptides-struct 
from the Long Range Graph Benchmark (LRGB)~\cite{dwivedi2022long}. Lipophilicity, 
AQSOL, and ZINC involve the prediction of individual molecular 
properties, while Peptides-struct requires the simultaneous 
prediction of eleven structural properties.

As summarized in Table~\ref{tab:datasets}, the selected 
benchmarks span a broad range of dataset sizes and graph 
structures, from small molecular graphs to substantially 
larger and denser protein graphs. They also cover binary 
and multiclass classification as well as single- and 
multi-target regression, allowing us to evaluate the 
framework across different graph-level learning settings.

All experiments use graph connectivity and discrete node 
and edge labels where available. Continuous node attributes 
and spatial coordinates are not used.

\begin{table}[b]
  \centering
  \caption{Summary of the benchmark datasets.}
  \label{tab:datasets}
  \footnotesize
  \setlength{\tabcolsep}{3.5pt}
  \begin{tabular}{l l r r r c}
    \toprule
    Dataset & Task & Graphs & Avg.\ nodes & Avg.\ edges & Edge labels \\
    \midrule
    MUTAG           & 2 classes  & 188    & 17.9  & 19.8  & \checkmark \\
    PTC\_FM         & 2 classes  & 349    & 14.1  & 14.5  & \checkmark \\
    BZR             & 2 classes  & 405    & 35.8  & 38.4  & -- \\
    COX2            & 2 classes  & 467    & 41.2  & 43.4  & -- \\
    ENZYMES         & 6 classes  & 600    & 32.6  & 62.1  & -- \\
    PROTEINS        & 2 classes  & 1{,}113 & 39.1  & 72.8  & -- \\
    DD              & 2 classes  & 1{,}178 & 284.3 & 715.7 & -- \\
    NCI1            & 2 classes  & 4{,}110 & 29.9  & 32.3  & -- \\
    \midrule
    Lipophilicity   & 1 target   & 4{,}200  & 27.0  & 29.5  & \checkmark \\
    AQSOL           & 1 target   & 9{,}833  & 17.6  & 17.9  & \checkmark \\
    ZINC            & 1 target   & 12{,}000 & 23.2  & 24.9  & \checkmark \\
    Peptides-struct & 11 targets & 15{,}535 & 150.9 & 153.7 & \checkmark \\
    \bottomrule
  \end{tabular}
\end{table}

\subsection{Model Configuration and Evaluation Protocol}

We compare VSGL against two representative GNN architectures, 
GCN and GIN, as introduced in Section~\ref{sec:preliminary}. 
Both models employ four message-passing layers with a hidden 
dimensionality of 128, residual connections, and global sum 
pooling. They are trained using the Adam optimizer with an 
initial learning rate of $10^{-3}$ and a batch size of 128. 
Classification models are trained for 100 epochs using 
cross-entropy loss, while regression models are trained 
for up to 300 epochs using L1 loss. Model selection is based on validation 
performance.

For VSGL, we set the number of WL refinement rounds to
$R=3$, spike diffusion hops to $K=4$, logarithmic bin
resolution to $\rho=2$, and topology branch weight to
$\beta=0.5$. The readout employs an RBF kernel, with
the regularization strength $\lambda$ selected through leave-one-out
error on the training set.  The main comparisons are conducted at a total 
hypervector dimensionality of $D=20{,}000$, with additional 
experiments covering dimensions from $100$ to $100{,}000$ 
to evaluate the effect of dimensionality.

Classification experiments follow stratified 10-fold
cross-validation, while regression experiments use the
predefined dataset splits where available and random
80/10/10 splits otherwise. All experiments are repeated with four random seeds, using identical test partitions across models.

Predictive performance is evaluated using classification 
accuracy and, for regression, root mean squared error (RMSE) 
and mean absolute error (MAE). Computational efficiency is 
evaluated in terms of training time and average inference 
time per graph, measured using GPU-synchronized wall-clock 
timing.
 
\section{Results and Discussion}
\label{sec:discussion}

\begin{figure*}[ht]
  \centering
  \includegraphics{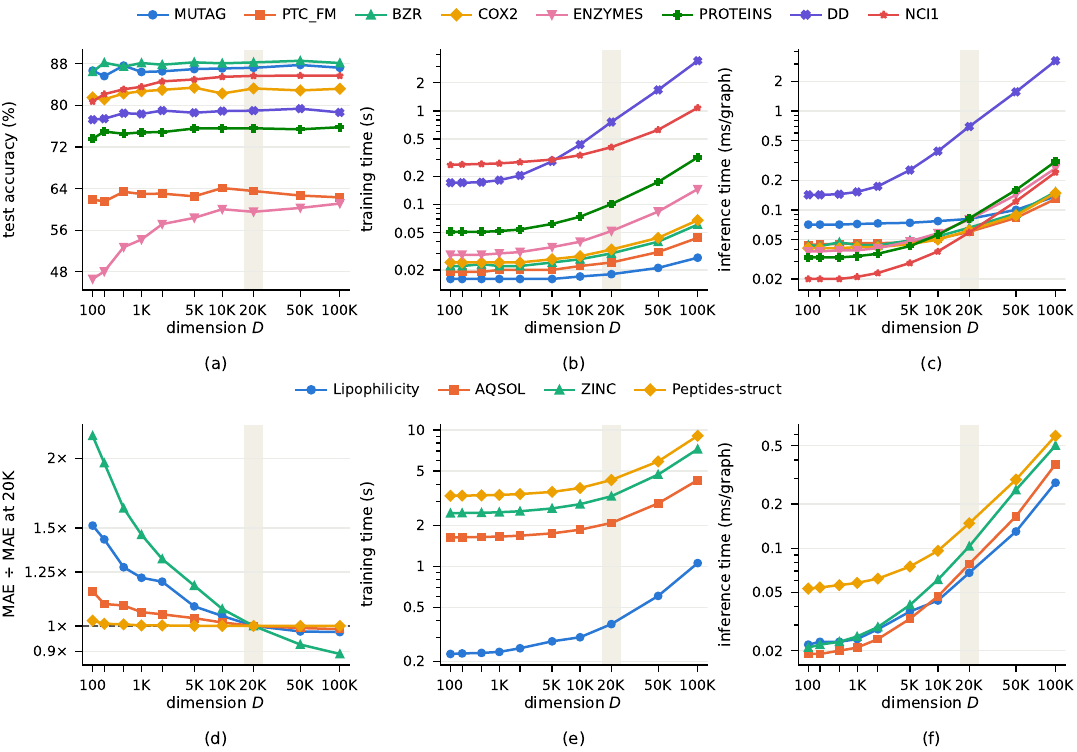}
  \caption{Effect of hypervector dimensionality $D$ on predictive performance, training time, and inference latency for graph classification (a--c) and graph regression (d--f). Regression errors in (d) are normalized by the test MAE at $D = 20{,}000$.}
  \label{fig:dim}
\end{figure*}
  
\subsection{Predictive Performance}

\begin{table}[t]
  \centering
  \caption{Graph classification accuracy (\%) at $D = 20{,}000$, reported as mean $\pm$ standard deviation over four seeds.}
  \label{tab:cls}
  \footnotesize
  \setlength{\tabcolsep}{14pt}
  \begin{tabular}{l ccc}
    \toprule
    \textbf{Dataset} & \textbf{GCN} & \textbf{GIN} & \textbf{VSGL} \\
    \midrule
    MUTAG    & 76.8\sd{1.1} & 85.5\sd{1.5} & \textbf{87.2}\sd{1.5} \\
    PTC\_FM  & 59.7\sd{1.9} & 60.1\sd{1.5} & \textbf{63.5}\sd{1.5} \\
    BZR      & 83.6\sd{0.7} & 84.5\sd{0.9} & \textbf{88.3}\sd{0.4} \\
    COX2     & 81.1\sd{1.7} & 80.4\sd{1.6} & \textbf{83.3}\sd{0.4} \\
    ENZYMES  & 42.5\sd{1.4} & 50.2\sd{1.2} & \textbf{59.5}\sd{1.2} \\
    PROTEINS & 73.6\sd{0.9} & 73.3\sd{0.7} & \textbf{75.6}\sd{0.3} \\
    DD       & 73.2\sd{1.0} & 73.9\sd{0.5} & \textbf{79.0}\sd{0.3} \\
    NCI1     & 76.7\sd{0.3} & 80.2\sd{0.2} & \textbf{85.7}\sd{0.2} \\
    \bottomrule
  \end{tabular}
\end{table}

\subsubsection{Graph Classification}

Table~\ref{tab:cls} compares the classification accuracy of 
VSGL at $D=20{,}000$ against GCN and GIN baselines.
VSGL achieves the highest mean accuracy across all eight 
benchmarks. The gains are particularly pronounced on ENZYMES, the multiclass classification benchmark, where VSGL achieves an accuracy of 59.5\%, improving over GIN by 9.3 percentage points (pp) and over GCN by 17.0~pp. 	Notable improvements are also observed on DD and NCI1, which represent larger graph structures and a larger collection of graphs, respectively.

\subsubsection{Graph Regression}

As shown in Table~\ref{tab:reg}, VSGL achieves lower RMSE than both GNN baselines across all four regression benchmarks, with reductions of up to 58.5\% relative to the stronger baseline (i.e., from 3.820 for GIN to 1.585 on AQSOL). Considering the standard evaluation metric of each benchmark, indicated by the shaded entries in the table, VSGL achieves the lowest mean error on three of the four datasets.

\begin{table}[ht]
  \centering
  \caption{Graph regression errors at $D = 20{,}000$, reported as mean $\pm$ standard deviation over four seeds (lower is better). Shaded rows mark the standard evaluation metric of each benchmark.}
  \label{tab:reg}
  \footnotesize
  \setlength{\tabcolsep}{5pt}
  \begin{tabular}{l l ccc}
    \toprule
    \textbf{Dataset} & \textbf{Metric} & \textbf{GCN} & \textbf{GIN} & \textbf{VSGL} \\
    \midrule
    \multirow{2}{*}{Lipophilicity} & \stdm RMSE & \stdm 0.699\sd{0.046} & \stdm 0.622\sd{0.027} & \stdm \textbf{0.613}\sd{0.019} \\
                                   & MAE        & 0.493\sd{0.020} & \textbf{0.433}\sd{0.016} & 0.444\sd{0.013} \\
    \midrule
    \multirow{2}{*}{AQSOL}         & RMSE       & 4.018\sd{0.122} & 3.820\sd{0.059} & \textbf{1.585}\sd{0.006} \\
                                   & \stdm MAE  & \stdm 1.658\sd{0.021} & \stdm 1.640\sd{0.012} & \stdm \textbf{1.174}\sd{0.004} \\
    \midrule
    \multirow{2}{*}{ZINC}          & RMSE       & 1.019\sd{0.026} & 0.760\sd{0.045} & \textbf{0.669}\sd{0.004} \\
                                   & \stdm MAE  & \stdm 0.416\sd{0.010} & \stdm \textbf{0.319}\sd{0.020} & \stdm 0.406\sd{0.006} \\
    \midrule
    \multirow{2}{*}{Peptides-struct} & RMSE     & 0.514\sd{0.004} & 0.499\sd{0.006} & \textbf{0.447}\sd{0.001} \\
                                   & \stdm MAE  & \stdm 0.275\sd{0.003} & \stdm 0.266\sd{0.001} & \stdm \textbf{0.250}\sd{0.000} \\
    \bottomrule
  \end{tabular}
\end{table}

Peptides-struct is the most demanding regression benchmark in our study, combining the largest graphs among the regression benchmarks (about 151 nodes on average), the largest number of graphs (15,535), and eleven targets predicted jointly. On this benchmark, VSGL reduces MAE and RMSE by 6.0\% and 10.4\%, respectively, compared with GIN.

On Lipophilicity, the small differences in both RMSE (its standard metric) and MAE between VSGL and GIN fall within the variation across seeds. ZINC is the only benchmark where GIN attains a clearly lower MAE, though VSGL still improves over GCN on MAE and outperforms both GNNs on RMSE. Part of this contrast between RMSE and MAE stems from the training objectives, as the ridge readout minimizes squared error whereas the GNN baselines are trained directly with L1 loss. The consistent improvement in RMSE is particularly relevant in applications 
where large prediction errors are costly, since RMSE penalizes 
such errors more strongly.

\subsection{Computational Efficiency}

\begin{table}[b]
  \centering
  \caption{Training time per model and inference time per graph at $D = 20{,}000$. The speed-up is measured against the faster GNN.}
  \label{tab:time}
  \footnotesize
  \setlength{\tabcolsep}{2.7pt}
  \begin{tabular}{l cccc ccc}
    \toprule
    \multirow{2}{*}{\textbf{Dataset}} & \multicolumn{4}{c}{Training time (s) $\downarrow$} & \multicolumn{3}{c}{Inference (ms/graph) $\downarrow$} \\
    \cmidrule(lr){2-5} \cmidrule(lr){6-8}
     & \textbf{GCN} & \textbf{GIN} & \textbf{VSGL} & \textbf{Speed-up} & \textbf{GCN} & \textbf{GIN} & \textbf{VSGL} \\
    \midrule
    MUTAG         & 1.78   & 1.70   & 0.018 & \textbf{94.2$\times$} & 0.199 & 0.151 & 0.081 \\
    PTC\_FM       & 2.49   & 2.36   & 0.024 & \textbf{98.2$\times$} & 0.115 & 0.088 & 0.060 \\
    BZR           & 2.67   & 2.57   & 0.030 & \textbf{85.7$\times$} & 0.101 & 0.078 & 0.066 \\
    COX2          & 2.77   & 2.65   & 0.033 & \textbf{80.2$\times$} & 0.091 & 0.071 & 0.062 \\
    ENZYMES       & 3.66   & 3.55   & 0.052 & \textbf{68.3$\times$} & 0.075 & 0.059 & 0.080 \\
    PROTEINS      & 6.50   & 6.30   & 0.101 & \textbf{62.4$\times$} & 0.047 & 0.039 & 0.082 \\
    DD            & 13.97  & 13.45  & 0.761 & \textbf{17.7$\times$} & 0.095 & 0.083 & 0.697 \\
    NCI1          & 22.02  & 21.63  & 0.410 & \textbf{52.8$\times$} & 0.032 & 0.027 & 0.059 \\
    \midrule
    
    Lipophilicity & 33.33  & 31.68  & 0.376 & \textbf{84.3$\times$} & 0.033 & 0.028 & 0.068 \\
    AQSOL         & 53.20  & 67.25  & 2.08  & \textbf{25.6$\times$} & 0.028 & 0.025 & 0.078 \\
    ZINC          & 119.53 & 115.66 & 3.26  & \textbf{35.5$\times$} & 0.028 & 0.024 & 0.103 \\
    Peptides-struct      & 173.49 & 156.65 & 4.29  & \textbf{36.5$\times$} & 0.042 & 0.030 & 0.148 \\
    \bottomrule\textbf{}
  \end{tabular}
\end{table}

Table~\ref{tab:time} summarizes total training time per model and average inference latency per graph at $D = 20{,}000$. VSGL substantially reduces training time across all twelve 
benchmarks, achieving speed-ups of $17.7\times$ to $98.2\times$ 
for classification and $25.6\times$ to $84.3\times$ for regression 
relative to the faster GNN baseline on each dataset.
Training requires less than one second for all classification datasets 
and less than five seconds for any regression dataset. 
On the largest dataset, Peptides-struct, VSGL completes training in just 4.29 seconds, compared to 173.49 seconds for GCN and 156.65 seconds for GIN.
Beyond reducing the cost of individual training runs, 
such low training times are particularly attractive in settings 
that require frequent model refitting, repeated experimentation, 
or adaptation to newly available data.

At inference time with $D=20{,}000$, VSGL operates well below one 
millisecond per graph across all benchmarks. On the four 
smaller molecular classification datasets (MUTAG, PTC\_FM, 
BZR, and COX2), VSGL is faster than both GCN and GIN, while 
requiring longer inference times on the remaining benchmarks. 
However, the dimensionality of the VSGL representation provides 
a direct means of further improving the efficiency, as 
investigated in Section~\ref{sec:dim}.

\subsection{Effect of Hypervector Dimensionality}
\label{sec:dim}

Fig.~\ref{fig:dim} shows how predictive performance, training time, and inference latency vary across hypervector dimensions from $D = 100$ to $D = 100{,}000$. 
For regression, MAE is normalized by its corresponding 
value at $D=20{,}000$ to facilitate comparison across 
datasets with different target scales (Fig.~\ref{fig:dim}(d)).

\subsubsection{Graph Classification}

As shown in Fig.~\ref{fig:dim}(a), VSGL maintains strong 
classification performance even at substantially reduced 
dimensionalities. At $D=500$, a $40\times$ reduction in 
dimensionality from the reference configuration, VSGL retains 
higher mean accuracy than both GNN baselines across all eight 
benchmarks, while achieving training speed-ups ranging from 
$78\times$ to $124\times$ relative to the faster GNN (Fig.~\ref{fig:dim}(b)). This reduction 
in dimensionality also translates into faster inference on 
seven of the eight datasets, with speed-ups ranging from 
$1.18\times$ to $2.13\times$ over the faster GNN baseline (Fig.~\ref{fig:dim}(c)). On the DD dataset, which contains substantially larger graph structures, the inference gap is considerably narrowed 
(0.144 ms per graph for VSGL versus 0.083 ms for GIN), 
while retaining 4.6~pp higher accuracy 
and approximately $78\times$ training speed-up.

\subsubsection{Graph Regression}

Graph regression generally exhibits a stronger dependence on 
hypervector dimensionality (Fig.~\ref{fig:dim}(d)). This 
can be attributed to the need to preserve finer geometric 
relationships between graph representations for continuous 
property prediction, making regression more sensitive to 
cross-talk noise at lower dimensions. However, this sensitivity 
varies considerably across benchmarks.

On Peptides-struct, VSGL achieves an MAE of 0.256 at just 
$D = 100$, outperforming both GNN baselines while predicting 
eleven structural properties simultaneously. Similarly, on 
AQSOL, VSGL achieves an MAE of 1.278 at $D = 500$, well below 
GIN's 1.640, with an inference time of 0.020~ms per graph, 
faster than both GNN baselines.

Lipophilicity and ZINC benefit more from higher-dimensional 
representations, while training costs remain substantially 
below those of the GNN baselines throughout the evaluated 
dimensionality range (Fig.~\ref{fig:dim}(e)). On Lipophilicity, 
increasing $D$ to $50{,}000$ brings the MAE to the level of GIN 
(0.433) and further reduces the RMSE to 0.600, while training 
remains approximately $52\times$ faster. On ZINC, increasing 
the dimensionality from $20{,}000$ to $100{,}000$ reduces MAE 
from 0.406 to 0.362 and RMSE from 0.669 to 0.617. Although 
the MAE remains above that of GIN, VSGL achieves a lower RMSE 
while retaining a training speed-up of approximately $16\times$. 
These improvements come at the expense of increased inference 
time, as shown in Fig.~\ref{fig:dim}(f).

\section{Conclusion}
\label{sec:conclusion}

In this paper, we presented VSGL, a unified hyperdimensional framework for graph classification and regression. By integrating complementary attribute and topological information through a dual-branch encoding architecture, VSGL achieved consistent improvements over the evaluated GNN baselines in terms of classification accuracy and regression RMSE, while substantially reducing training time. Our dimensionality analysis further demonstrated that hypervector size provides a direct means of balancing representational capacity and computational cost according to task requirements. 

Future work will focus on the software-hardware co-design of VSGL for deployment on edge, neuromorphic, and in-memory computing platforms, toward energy-efficient and low-latency graph learning.


\bibliographystyle{IEEEtran}
\bibliography{ref}

@inproceedings{cong2026hypergraphx,
  title={Hypergraphx: Graph transductive learning with hyperdimensional computing and message passing},
  author={Cong, Guojing and Potok, Thomas and Poursiami, Hamed and Parsa, Maryam},
  booktitle={Proceedings of the International Conference on Neuromorphic Systems},
  pages={39--43},
  year={2026}
}

@article{schuman2022opportunities,
  title={Opportunities for neuromorphic computing algorithms and applications},
  author={Schuman, Catherine D and Kulkarni, Shruti R and Parsa, Maryam and Mitchell, J Parker and Date, Prasanna and Kay, Bill},
  journal={Nature computational science},
  volume={2},
  number={1},
  pages={10--19},
  year={2022},
  publisher={Nature Publishing Group US, New York}
}

@article{poduval2022graphd,
  title={Graphd: Graph-based hyperdimensional memorization for brain-like cognitive learning},
  author={Poduval, Prathyush and Alimohamadi, Haleh and Zakeri, Ali and Imani, Farhad and Najafi, M Hassan and Givargis, Tony and Imani, Mohsen},
  journal={Frontiers in Neuroscience},
  volume={16},
  pages={757125},
  year={2022},
  publisher={Frontiers Media SA}
}

@article{wu2018moleculenet,
  author  = {Wu, Zhenqin and Ramsundar, Bharath and Feinberg, Evan N. and Gomes, Joseph and Geniesse, Caleb and Pappu, Aneesh S. and Leswing, Karl and Pande, Vijay},
  title   = {{MoleculeNet}: A Benchmark for Molecular Machine Learning},
  journal = {Chemical Science},
  volume  = {9},
  number  = {2},
  pages   = {513--530},
  year    = {2018}
}

@inproceedings{gilmer2017neural,
  author    = {Gilmer, Justin and Schoenholz, Samuel S. and Riley, Patrick F. and Vinyals, Oriol and Dahl, George E.},
  title     = {Neural Message Passing for Quantum Chemistry},
  booktitle = {Proceedings of the 34th International Conference on Machine Learning (ICML)},
  series    = {Proceedings of Machine Learning Research},
  volume    = {70},
  pages     = {1263--1272},
  year      = {2017}
}

@inproceedings{kipf2017gcn,
  author    = {Kipf, Thomas N. and Welling, Max},
  title     = {Semi-Supervised Classification with Graph Convolutional Networks},
  booktitle = {International Conference on Learning Representations (ICLR)},
  year      = {2017}
}

@inproceedings{xu2019gin,
  author    = {Xu, Keyulu and Hu, Weihua and Leskovec, Jure and Jegelka, Stefanie},
  title     = {How Powerful are Graph Neural Networks?},
  booktitle = {International Conference on Learning Representations (ICLR)},
  year      = {2019}
}

@article{wu2025survey,
  title={Survey on characterizing and understanding GNNs from a computer architecture perspective},
  author={Wu, Meng and Yan, Mingyu and Li, Wenming and Ye, Xiaochun and Fan, Dongrui and Xie, Yuan},
  journal={IEEE Transactions on Parallel and Distributed Systems},
  volume={36},
  number={3},
  pages={537--552},
  year={2025},
  publisher={IEEE}
}

@article{abadal2022computing,
  author  = {Abadal, Sergi and Jain, Akshay and Guirado, Robert and L{\'o}pez-Alonso, Jorge and Alarc{\'o}n, Eduard},
  title   = {Computing Graph Neural Networks: A Survey from Algorithms to Accelerators},
  journal = {ACM Computing Surveys},
  volume  = {54},
  number  = {9},
  pages   = {191:1--191:38},
  year    = {2022},
  doi     = {10.1145/3477141}
}

@article{kanerva2009hyperdimensional,
  author  = {Kanerva, Pentti},
  title   = {Hyperdimensional Computing: An Introduction to Computing in Distributed Representation with High-Dimensional Random Vectors},
  journal = {Cognitive Computation},
  volume  = {1},
  number  = {2},
  pages   = {139--159},
  year    = {2009},
  doi     = {10.1007/s12559-009-9009-8}
}

@article{kleyko2022survey,
  author  = {Kleyko, Denis and Rachkovskij, Dmitri A. and Osipov, Evgeny and Rahimi, Abbas},
  title   = {A Survey on Hyperdimensional Computing aka Vector Symbolic Architectures, Part {I}: Models and Data Transformations},
  journal = {ACM Computing Surveys},
  volume  = {55},
  number  = {6},
  pages   = {130:1--130:40},
  year    = {2022}
}

@article{kleyko2022vector,
  title={Vector symbolic architectures as a computing framework for emerging hardware},
  author={Kleyko, Denis and Davies, Mike and Frady, Edward Paxon and Kanerva, Pentti and Kent, Spencer J and Olshausen, Bruno A and Osipov, Evgeny and Rabaey, Jan M and Rachkovskij, Dmitri A and Rahimi, Abbas and others},
  journal={Proceedings of the IEEE},
  volume={110},
  number={10},
  pages={1538--1571},
  year={2022},
  publisher={IEEE}
}

@article{karunaratne2020inmemory,
  author  = {Karunaratne, Geethan and Le Gallo, Manuel and Cherubini, Giovanni and Benini, Luca and Rahimi, Abbas and Sebastian, Abu},
  title   = {In-Memory Hyperdimensional Computing},
  journal = {Nature Electronics},
  volume  = {3},
  number  = {6},
  pages   = {327--337},
  year    = {2020}
}

@inproceedings{kang2022relhd,
  author    = {Kang, Jaeyoung and Zhou, Minxuan and Bhansali, Abhinav and Xu, Weihong and Thomas, Anthony and Rosing, Tajana},
  title     = {{RelHD}: A Graph-Based Learning on {FeFET} with Hyperdimensional Computing},
  booktitle = {Proceedings of the IEEE 40th International Conference on Computer Design (ICCD)},
  pages     = {553--560},
  year      = {2022},
  doi       = {10.1109/ICCD56317.2022.00087}
}

@inproceedings{dalvi2025hdgl,
  author    = {Dalvi, Abhishek and Honavar, Vasant G.},
  title     = {Hyperdimensional Representation Learning for Node Classification and Link Prediction},
  booktitle = {Proceedings of the Eighteenth ACM International Conference on Web Search and Data Mining (WSDM)},
  pages     = {88--97},
  year      = {2025},
  doi       = {10.1145/3701551.3703492}
}

@inproceedings{nunes2022graphhd,
  author    = {Nunes, Igor and Heddes, Mike and Givargis, Tony and Nicolau, Alexandru and Veidenbaum, Alexander V.},
  title     = {{GraphHD}: Efficient Graph Classification Using Hyperdimensional Computing},
  booktitle = {Design, Automation \& Test in Europe Conference \& Exhibition (DATE)},
  pages     = {1485--1490},
  year      = {2022}
}

@inproceedings{poursiami2026vs,
  title={VS-graph: Scalable and efficient graph classification using hyperdimensional computing},
  author={Poursiami, Hamed and Snyder, Shay and Cong, Guojing and Potok, Thomas and Parsa, Maryam},
  booktitle={2026 Neuro Inspired Computational Elements (NICE)},
  pages={1--7},
  year={2026},
  organization={IEEE}
}

@inproceedings{verges2024molecular,
  author    = {Verg{\'e}s, Pere and Nunes, Igor and Heddes, Mike and Givargis, Tony and Nicolau, Alexandru},
  title     = {Molecular Classification Using Hyperdimensional Graph Classification},
  booktitle = {International Joint Conference on Neural Networks (IJCNN)},
  pages     = {1--8},
  year      = {2024},
  doi       = {10.1109/IJCNN60899.2024.10650746}
}

@article{jones2024hdbind,
  author  = {Jones, Derek and Zhang, Xiaohua and Bennion, Brian J. and Pinge, Sumukh and Xu, Weihong and Kang, Jaeyoung and Khaleghi, Behnam and Moshiri, Niema and Allen, Jonathan E. and Rosing, Tajana S.},
  title   = {{HDBind}: Encoding of Molecular Structure with Hyperdimensional Binary Representations},
  journal = {Scientific Reports},
  volume  = {14},
  number  = {1},
  pages   = {29025},
  year    = {2024},
  doi     = {10.1038/s41598-024-80009-w}
}

@inproceedings{gobin2024exploration,
  author    = {Gobin, Derek and Snyder, Shay and Cong, Guojing and Kulkarni, Shruti R. and Schuman, Catherine and Parsa, Maryam},
  title     = {Exploration of Novel Neuromorphic Methodologies for Materials Applications},
  booktitle = {Proceedings of the International Conference on Neuromorphic Systems (ICONS)},
  pages     = {282--286},
  year      = {2024},
  doi       = {10.1109/ICONS62911.2024.00049}
}

@article{teufel2026hyper,
  title={Hyper-Dimensional Fingerprints as Molecular Representations},
  author={Teufel, Jonas and Torresi, Luca and Eberhard, Andr{\'e} and Friederich, Pascal},
  journal={arXiv preprint arXiv:2604.27810},
  year={2026}
}

@article{plate1995holographic,
  author  = {Plate, Tony A.},
  title   = {Holographic Reduced Representations},
  journal = {IEEE Transactions on Neural Networks},
  volume  = {6},
  number  = {3},
  pages   = {623--641},
  year    = {1995}
}

@article{thomas2021theoretical,
  author  = {Thomas, Anthony and Dasgupta, Sanjoy and Rosing, Tajana},
  title   = {A Theoretical Perspective on Hyperdimensional Computing},
  journal = {Journal of Artificial Intelligence Research},
  volume  = {72},
  pages   = {215--249},
  year    = {2021}
}

@article{weisfeiler1968reduction,
  author  = {Weisfeiler, Boris and Leman, Andrei},
  title   = {The Reduction of a Graph to Canonical Form and the Algebra Which Appears Therein},
  journal = {Nauchno-Technicheskaya Informatsia},
  volume  = {2},
  number  = {9},
  pages   = {12--16},
  year    = {1968}
}

@article{shervashidze2011weisfeiler,
  author  = {Shervashidze, Nino and Schweitzer, Pascal and van Leeuwen, Erik Jan and Mehlhorn, Kurt and Borgwardt, Karsten M.},
  title   = {{Weisfeiler-Lehman} Graph Kernels},
  journal = {Journal of Machine Learning Research},
  volume  = {12},
  pages   = {2539--2561},
  year    = {2011}
}

@inproceedings{paszke2019pytorch,
  author    = {Paszke, Adam and Gross, Sam and Massa, Francisco and Lerer, Adam and Bradbury, James and Chanan, Gregory and Killeen, Trevor and Lin, Zeming and Gimelshein, Natalia and Antiga, Luca and Desmaison, Alban and K{\"o}pf, Andreas and Yang, Edward and DeVito, Zachary and Raison, Martin and Tejani, Alykhan and Chilamkurthy, Sasank and Steiner, Benoit and Fang, Lu and Bai, Junjie and Chintala, Soumith},
  title     = {{PyTorch}: An Imperative Style, High-Performance Deep Learning Library},
  booktitle = {Advances in Neural Information Processing Systems (NeurIPS)},
  volume    = {32},
  pages     = {8024--8035},
  year      = {2019}
}

@inproceedings{fey2019fast,
  author    = {Fey, Matthias and Lenssen, Jan Eric},
  title     = {Fast Graph Representation Learning with {PyTorch Geometric}},
  booktitle = {ICLR Workshop on Representation Learning on Graphs and Manifolds},
  year      = {2019}
}

@inproceedings{morris2020tudataset,
  author    = {Morris, Christopher and Kriege, Nils M. and Bause, Franka and Kersting, Kristian and Mutzel, Petra and Neumann, Marion},
  title     = {{TUDataset}: A Collection of Benchmark Datasets for Learning with Graphs},
  booktitle = {ICML Workshop on Graph Representation Learning and Beyond (GRL+)},
  year      = {2020}
}

@article{dwivedi2023benchmarking,
  author  = {Dwivedi, Vijay Prakash and Joshi, Chaitanya K. and Luu, Anh Tuan and Laurent, Thomas and Bengio, Yoshua and Bresson, Xavier},
  title   = {Benchmarking Graph Neural Networks},
  journal = {Journal of Machine Learning Research},
  volume  = {24},
  number  = {43},
  pages   = {1--48},
  year    = {2023}
}

@article{stokes2020deep,
  title={A deep learning approach to antibiotic discovery},
  author={Stokes, Jonathan M and Yang, Kevin and Swanson, Kyle and Jin, Wengong and Cubillos-Ruiz, Andres and Donghia, Nina M and MacNair, Craig R and French, Shawn and Carfrae, Lindsey A and Bloom-Ackermann, Zohar and others},
  journal={Cell},
  volume={180},
  number={4},
  pages={688--702},
  year={2020},
  publisher={Elsevier}
}

@article{gligorijevic2021structure,
  title={Structure-based protein function prediction using graph convolutional networks},
  author={Gligorijevi{\'c}, Vladimir and Renfrew, P Douglas and Kosciolek, Tomasz and Leman, Julia Koehler and Berenberg, Daniel and Vatanen, Tommi and Chandler, Chris and Taylor, Bryn C and Fisk, Ian M and Vlamakis, Hera and others},
  journal={Nature communications},
  volume={12},
  number={1},
  pages={3168},
  year={2021},
  publisher={Nature Publishing Group UK, London}
}

@inproceedings{dwivedi2022long,
  author    = {Dwivedi, Vijay Prakash and Ramp{\'a}{\v{s}}ek, Ladislav and Galkin, Michael and Parviz, Ali and Wolf, Guy and Luu, Anh Tuan and Beaini, Dominique},
  title     = {Long Range Graph Benchmark},
  booktitle = {Advances in Neural Information Processing Systems (NeurIPS)},
  volume    = {35},
  pages     = {22326--22340},
  year      = {2022}
}

@article{tahmasivand2026vesga,
  title={VeSGA: Microsecond, Microjoule Hyperdimensional Graph Classification through Algorithm-Hardware Co-Design},
  author={Tahmasivand, Ahmad and Poursiami, Hamed and Cong, Guojing and Schuman, Catherine and Adam, Gina and Potok, Thomas and Khasawneh, Khaled N and Parsa, Maryam},
  journal={arXiv preprint arXiv:2611.38453},
  year={2026}
}

@article{snyder2026qfhrr,
  title={qFHRR: Rethinking Fourier Holographic Reduced Representations through Quantized Phase and Integer Arithmetic},
  author={Snyder, Shay and Poursiami, Hamed and Parsa, Maryam},
  journal={arXiv preprint arXiv:2604.25939},
  year={2026}
}

@article{poursiami2025scalable,
  title={A scalable reinforcement learning framework inspired by hippocampal memory mechanisms for efficient contextual and sequential decision making},
  author={Poursiami, Hamed and Moshruba, Ayana and Cooper, Keiland W and Gobin, Derek and Kaiser, Md Abdullah-Al and Singh, Ankur and Noor, Rouhan and Shahbaba, Babak and Jaiswal, Akhilesh and Fortin, Norbert J and others},
  journal={Scientific Reports},
  volume={15},
  number={1},
  pages={25221},
  year={2025},
  publisher={Nature Publishing Group UK, London}
}
\end{document}